\documentclass[acmtog,nonacm]{acmart}

\usepackage{tikz}
\usepackage{tabularx}
\usepackage{booktabs}
\usepackage{multirow}

\usetikzlibrary{
    arrows.meta,
    positioning,
    fit,
    backgrounds,
    calc
}

\setcopyright{none}
\usepackage{etoolbox}
\makeatletter
\patchcmd{\@mktitle@i}{\raggedright}{\centering}
  {}{\PackageWarning{panoworld}{Title centering failed}}
\renewcommand{\@titlefont}{\normalfont\bfseries\fontsize{18}{21}\selectfont}
\renewcommand{\@typeset@author@line}{%
  \par\begingroup
    \centering
    \let\MakeUppercase\@firstofone
    \let\MakeTextUppercase\@firstofone
    \def\@authorfont{\normalfont\fontsize{11.5}{14}\selectfont}%
    \def\@affiliationfont{\normalfont\fontsize{10.5}{13}\selectfont}%
    \def\and{\hspace{1.25em}}%
    \@currentauthors\par
    \nobreak\vspace{4pt}%
    \@currentaffiliations\par
  \endgroup
  \def\@currentauthors{}\def\@currentaffiliations{}%
}
\makeatother

\begin{document}

\title[PanoWorld 2.0]{%
  PanoWorld 2.0: Closing the Loop for Whole-House%
  \texorpdfstring{\\}{ }%
   Reconstruction and Generation%
}

\author{Jinrang Jia}

\author{Yifeng Shi}
\authornote{Corresponding author.}

\author{Zhenjia Li}

\author{Mingwei Xing}

\author{Xinliang Wang}

\affiliation{%
  \institution{KE Holdings Inc.}
  \city{Beijing}
  \country{China}
}

\renewcommand{\shortauthors}{Jia et al.}

\begin{abstract}
Deriving diverse, renderable, and editable 3D assets from sparse observations of a single home remains a challenge in 3D world generation. While recent advances have enabled increasingly realistic scene synthesis, generated environments often lack the explicit spatial structure needed for subsequent editing and reuse.

We present PanoWorld 2.0, a unified framework that closes the loop between whole-house reconstruction and generation. At its core is PanoWorld-Inverse, a room-centric feed-forward network that jointly recovers a renderable 3D Gaussian scene and explicit spatial structure from sparse posed panoramas. The recovered structure comprises room regions, building elements, and scene contents. Sparse panoramic observations provide incomplete spatial coverage, while complex occlusions across rooms can lead to ambiguous feature associations during multiview fusion. To address these challenges, we organize spatial reasoning around rooms, which link local objects to the overall architecture. Predicted Gaussian centers provide a common geometric basis for lifting reconstruction and semantic features into a multiscale voxel pyramid. Entity-specific queries retrieve complementary spatial evidence, while room-centric relation attention exploits predicted geometric relationships to guide information exchange across entity types.

The recovered structure serves as the basis for an untextured white model, which can be optionally modified through PanoWorld-Edit. Conditioned on the resulting geometry and style references, PanoWorld synthesizes multiple whole-house panorama sequences. Reconstructing each sequence with PanoWorld-Inverse yields a distinct, structured 3D asset that can itself serve as the starting point for further generation.

To evaluate whole-house reconstruction, we introduce a benchmark of 3,118 professionally furnished residential scenes. On 500 held-out homes, our fine-tuned model achieves an input-view PSNR of \(30.37\,\mathrm{dB}\) and F1 scores of 87.47\%, 53.69\%, and 23.56\% at an IoU threshold of 0.50 for room regions, building elements, and scene contents, respectively. An eight-round evaluation further reveals how geometric errors accumulate across successive rounds of generation and reconstruction, particularly for building elements and major furnishings.
\end{abstract}

\begin{teaserfigure}
  \centering
  \includegraphics[width=\textwidth,keepaspectratio]{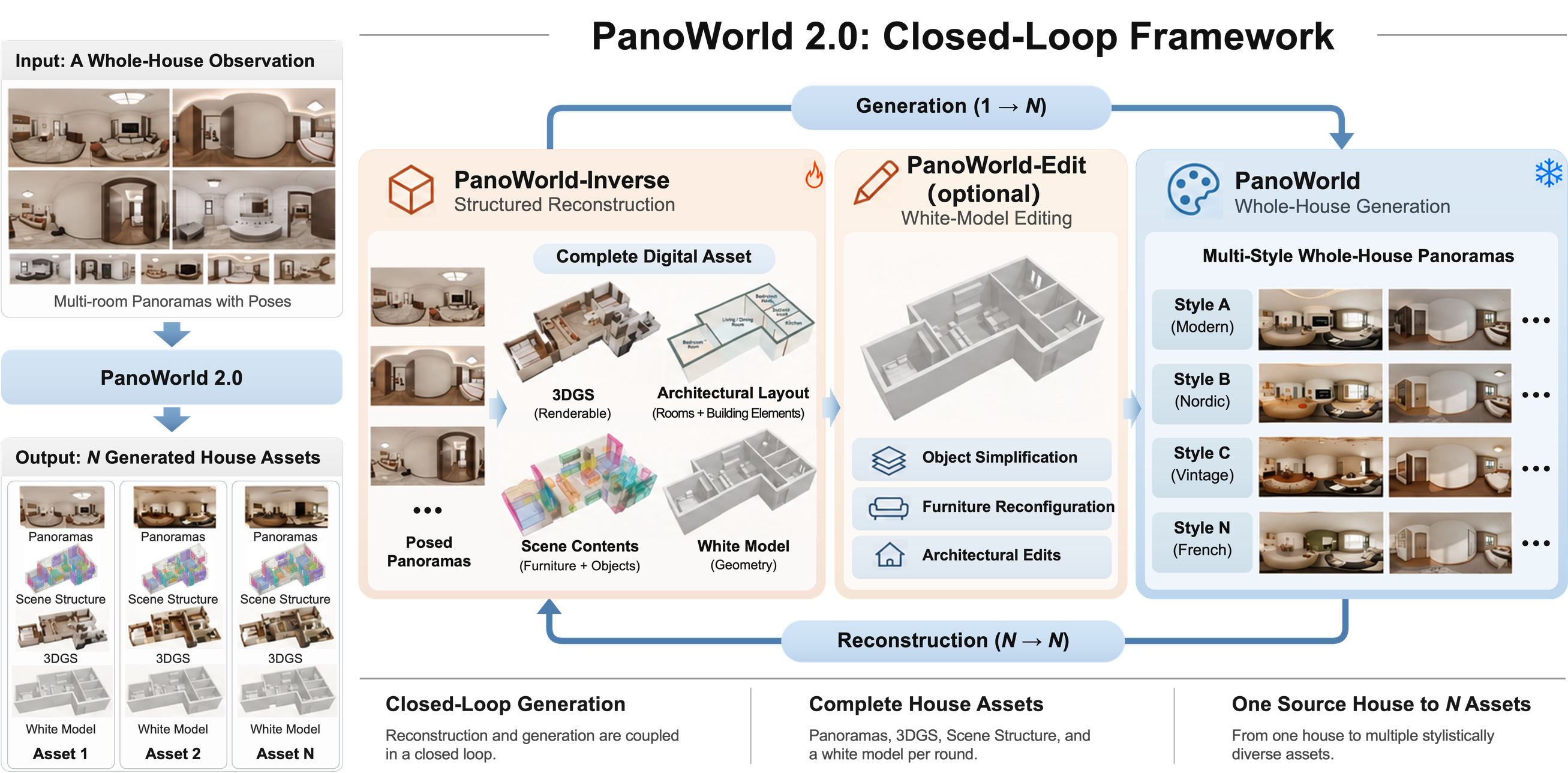}%
  \caption{\textbf{From one observed home to multiple 3D assets.} PanoWorld-Inverse recovers a Gaussian scene and explicit structure from posed panoramas. PanoWorld generates new panorama sequences from the assembled white model, optionally modified by PanoWorld-Edit, and style references. The same reconstruction network converts each sequence into a new whole-house asset.}
  \label{fig:teaser}
\end{teaserfigure}

\makeatletter
\let\PWoriginalfnsymbol\@fnsymbol
\renewcommand{\@fnsymbol}[1]{\textdagger}
\maketitle
\let\@fnsymbol\PWoriginalfnsymbol
\makeatother

\raggedbottom
\setlength{\emergencystretch}{2em}

\section{Introduction}
Reconstructing and synthesizing realistic, diverse 3D environments are central goals of 3D vision and generative modeling. Recent advances have substantially improved the recovery of real scenes from limited observations and the synthesis of new environments under spatial constraints. Yet an important question remains: how can observations of a single real scene give rise to multiple complete 3D assets? This question is particularly relevant to homes, where an asset must capture not only a renderable appearance but also room boundaries, architectural geometry, and the spatial arrangement of objects to support novel-view synthesis, structured editing, and subsequent generation. Rather than treating reconstruction or generation as an endpoint, we seek to connect the two so that an observed home can become the starting point for a diverse collection of digital homes.

Existing work has advanced complementary aspects of this goal. 3D Gaussian Splatting (3DGS)~\citep{kerbl2023gs} enables high-quality novel-view synthesis, while feed-forward methods such as AnySplat~\citep{jiang2025anysplat} amortize reconstruction across scenes. RoomFormer~\citep{yue2023roomformer}, PolyRoom~\citep{liu2024polyroom}, and SceneScript~\citep{avetisyan2024scenescript} recover explicit indoor scene structure. On the generative side, SpatialGen~\citep{fang2026spatialgen} synthesizes indoor scenes under 3D layout constraints, and PanoWorld~\citep{jia2026panoworld} combines a global geometric proxy with dynamic Gaussian spatial memory for coherent whole-house panorama generation. GenFusion~\citep{wu2025genfusion} and Ouroboros3D~\citep{wen2024ouroboros} establish feedback between reconstruction and generation to improve reconstruction quality or multiview consistency. In contrast to refining a target scene through geometric feedback, our goal is to derive multiple distinct whole-house assets from limited observations of one home, recovering both renderable appearance and multilevel spatial structure for each generated scene. This asset-level reconstruction--generation loop remains comparatively underexplored.

A central challenge is to jointly recover a renderable scene and its explicit spatial structure from sparse whole-house panoramas. Although each panorama offers a $360^\circ$ field of view, sparse camera coverage and occlusions from walls and furniture leave substantial regions unobserved. A home comprises distinct rooms connected through building elements; indiscriminate feature fusion across rooms can therefore introduce irrelevant or conflicting evidence. Moreover, room regions, building elements, and scene contents (furniture and objects) differ in geometric scale and representation but exhibit strong spatial dependencies: walls delimit rooms, doorways connect them, and furniture is constrained by the room it occupies. Independent predictions from shared features do not explicitly exploit these relationships. Structured whole-house reconstruction thus requires both entity-specific evidence retrieval and reliable geometric reasoning across entity types, without a pre-existing floor plan.

To this end, we present \textbf{PanoWorld~2.0} and its reconstruction network, \textbf{PanoWorld-Inverse}. Our key idea is to use rooms to relate local objects to the architecture of the home. In a single forward pass, the network predicts a Gaussian scene and explicit structure from sparse posed panoramas. Predicted Gaussian centers anchor patch features in a multiscale voxel pyramid. Content and building queries retrieve local evidence at multiple scales. Room queries combine whole-house context with local evidence that follows the predicted room contours as decoding proceeds. Room-centric relation attention then uses predicted geometry to weight messages exchanged between rooms and each of the two box groups.

We assemble an untextured geometric proxy, or white model, from the predicted structure (Fig.~\ref{fig:teaser}). Each branch can retain this model or use \textbf{PanoWorld-Edit} to modify its contents or layout. PanoWorld~\citep{jia2026panoworld} synthesizes panorama sequences conditioned on the resulting geometry and style references. We then reconstruct each sequence with PanoWorld-Inverse, so that its structure reflects the synthesized views and can guide the next round.

To compare pretrained models under a common adaptation protocol, we introduce 3,118 residential scenes with posed panoramas and aligned annotations of room footprints, building elements, and scene contents. The annotations cover 108 fine-grained classes of furniture and other objects across 15 categories. We provide 2,618 homes for supervised fine-tuning and hold out 500 for evaluation.

Our contributions are as follows:
\begin{enumerate}
\item \textbf{Closed-loop whole-house reconstruction and generation.} We introduce PanoWorld 2.0, which combines structured reconstruction, hierarchical scene editing, and conditional panorama generation to derive multiple renderable, structured whole-house assets from observations of a single home.
\item \textbf{Room-centric feed-forward structured reconstruction.} We introduce PanoWorld-Inverse, which jointly recovers a Gaussian scene and multilevel spatial structure. Gaussian-guided feature lifting grounds structured prediction in the reconstructed geometry, while heterogeneous queries and room-centric relation attention exploit complementary evidence and predicted geometric relationships across entity types.
\item \textbf{A whole-house benchmark and evaluation.} We provide 3,118 annotated homes with shared fine-tuning and evaluation splits. We evaluate input-view rendering and structured reconstruction, and examine geometric drift over repeated generation and reconstruction on a subset of homes.
\end{enumerate}

\section{Related Work}

\subsection{Feed-Forward 3D Reconstruction}
3DGS~\citep{kerbl2023gs} and its variants~\citep{yu2024mip,lu2024scaffold,kheradmand2024mcmc,jia2026you,xu2025cruise} achieve high-quality novel-view synthesis through per-scene optimization of Gaussian representations. Feed-forward approaches amortize this optimization across scenes, enabling reconstruction in a single forward pass. LRM~\citep{hong2024lrm} predicts an object radiance field from a single image. For scene reconstruction, pixelSplat~\citep{charatan2024pixelsplat} predicts Gaussians from image pairs, MVSplat~\citep{chen2024mvsplat} uses a plane-sweep cost volume, and AnySplat~\citep{jiang2025anysplat} jointly estimates Gaussians and camera parameters. MVP~\citep{kang2025multi} progressively coarsens spatial tokens and expands the set of interacting views to accommodate hundreds of input images. Related geometric reconstruction methods include DUSt3R~\citep{wang2024dust3r}, which predicts pairwise point maps, and VGGT~\citep{wang2025vggt}, which jointly estimates cameras, depth, point maps, and tracks.

For panoramas, PanSplat~\citep{zhang2025pansplat} predicts a spherical hierarchy of Gaussians, and PanoSplatt3R~\citep{ren2025panosplatt3r} reconstructs Gaussians from two unposed, wide-baseline views. CasaMaestro~\citep{ji2026casamaestro} estimates metric depth and camera poses for house-scale reconstruction. PanoWorld-LRM~\citep{jia2026panoworld} uses room-aware group attention to reduce cross-room interference in panoramic Gaussian reconstruction. PanoWorld-Inverse operates without input room assignments and uses the predicted Gaussian centers to anchor features for structural prediction.

\begin{figure*}
\centering
\includegraphics[width=\textwidth]{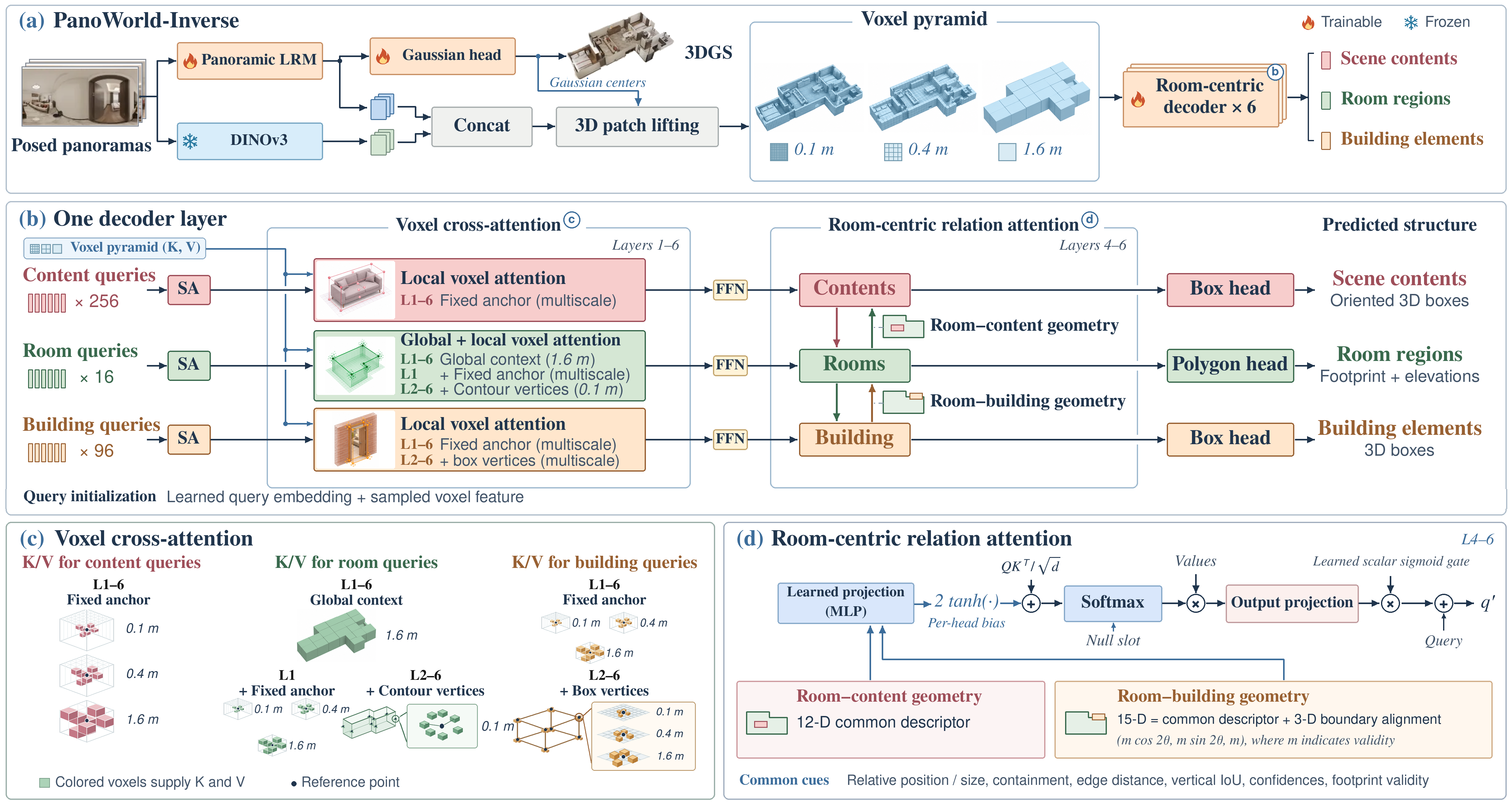}
\caption{\textbf{PanoWorld-Inverse.} (a) Predicted Gaussian centers lift aligned LRM and DINOv3 features into a multiscale voxel pyramid. (b) Each of six decoder layers updates content, room, and building queries and predicts their geometry. SA and FFN denote self-attention and a feed-forward network. (c) Content queries use fixed anchors. Room queries combine global context with local features, switching to contour vertices after layer 1. Building queries add box vertices to their fixed anchors from layer 2 onward. (d) In layers 4--6, predicted geometry biases room--box attention. A null slot and a learned scalar gate modulate messages.}
\label{fig:inverse}
\end{figure*}

\subsection{Structured Indoor Scene Reconstruction}
RoomFormer~\citep{yue2023roomformer} and PolyRoom~\citep{liu2024polyroom} recover floor plans from scan-derived maps using hierarchical room and corner queries and iterative contour refinement, respectively. NadirFloorNet~\citep{pintore2025nadirfloornet} uses registered panoramas, whereas MvFFN~\citep{li2026mvffn} links walls across unposed panoramas. At room scale, PanoContext-Former~\citep{dong2024panocontextformer} models layout--object relationships in a single panorama.

SceneScript~\citep{avetisyan2024scenescript} describes scenes with sequences of commands. SpatialLM~\citep{mao2025spatiallm} infers architectural elements and object boxes from point clouds, and Scenix~\citep{li2026scenix} predicts executable scene programs from sparse images. ObjectGS~\citep{zhu2025objectgs} associates Gaussians with object instances. In our decoder, room polygons provide geometric context for both box groups, which in turn inform room predictions.

\subsection{3D Scene Generation and Reconstruction--Generation Feedback}
HouseCrafter~\citep{chen2025housecrafter} reconstructs a house-scale mesh from floor-plan-conditioned RGB-D views. WorldMesh~\citep{schneider2026worldmesh} uses a mesh scaffold to guide multi-room image synthesis, and InSpace~\citep{koo2026inspace} generates a layout and separate textured assets from a panorama. SpatialGen~\citep{fang2026spatialgen} generates aligned appearance, geometry, and semantics under 3D layout constraints. Closely related to our goal, WorldComposer~\citep{lu2026worldcomposer} derives multiple simulation environments from real panoramas through semantic and geometric edits.

Ouroboros3D~\citep{wen2024ouroboros} feeds intermediate 3D reconstructions back into multiview diffusion for object generation. GenFusion~\citep{wu2025genfusion} uses a video diffusion model to improve scene reconstruction. Lyra~2.0~\citep{shen2026lyra2} lifts generated walkthrough videos into 3D, and Pano2World~\citep{li2026pano2world} uses a coarse Gaussian proxy to guide panorama synthesis and decodes a Gaussian scene from latent features. Holi-Spatial~360~\citep{gao2026holi} turns sparse panoramas into annotated multi-room 3D environments.

PanoWorld~\citep{jia2026panoworld} conditions panorama synthesis on a floor-plan-derived proxy and a dynamic Gaussian cache. Our loop uses the same network before and after synthesis. Each variant has its own Gaussian scene and predicted room, building, and content geometry, from which we can assemble the next geometric guide.

\section{PanoWorld 2.0: Framework Overview}

\subsection{Whole-House Asset Representation}
Let \(\mathcal P=\{(I_j,T_j)\}_{j=1}^{M}\) be a set of sparse observations of a home, with equirectangular RGB panorama \(I_j\) and known camera-to-world pose \(T_j\). We define a whole-house asset as
\[
\mathcal A=(\mathcal P,\mathcal G,\mathcal S,\mathcal W),
\qquad
\mathcal S=(\mathcal R,\mathcal B,\mathcal O).
\]

Here, \(\mathcal G\) is a renderable 3D Gaussian representation and \(\mathcal S\) describes the scene structure. Within \(\mathcal S\), \(\mathcal R\) represents room regions as polygons with floor and ceiling elevations, while \(\mathcal B\) and \(\mathcal O\) contain 3D bounding boxes for building elements and scene contents, respectively. To assemble the untextured white model \(\mathcal W\), we procedurally generate walls, floors, and ceilings from \(\mathcal R\) and \(\mathcal B\), then add doors, windows, openings, and railings as specified by \(\mathcal B\). We retrieve object proxies from an existing library and place them according to \(\mathcal O\). All geometry and camera poses share a metric coordinate frame. Our goal is to reconstruct a source asset from \(\mathcal P_0\) and use it to derive multiple whole-house assets under different style conditions and optional geometric edits.

\subsection{Reconstruction--Generation Loop}
Figure~\ref{fig:teaser} illustrates the three operations in the loop. Reconstruction \(R\) combines PanoWorld-Inverse with white-model assembly. Editing \(E\) retains, removes, or revises selected geometry. Generation \(G\) uses PanoWorld~\citep{jia2026panoworld} to synthesize panoramas from rendered geometric guides and a style reference.

Given the source asset \(\mathcal A_0=R(\mathcal P_0)\), each branch \(i\in\{1,\ldots,N\}\) yields
\[
\begin{aligned}
\widetilde{\mathcal W}_i &= E(\mathcal W_0,e_i),\\
\mathcal P_i &= G(\widetilde{\mathcal W}_i,s_i,\mathbf T_i),\\
\mathcal A_i &= R(\mathcal P_i).
\end{aligned}
\]
Here \(e_i\), \(s_i\), and \(\mathbf T_i\) specify the edit, style reference, and target poses. The output \(\mathcal P_i\) pairs each synthesized panorama with its target pose. Reconstructing these observations lets \(\mathcal S_i\) include newly synthesized objects. The resulting \(\mathcal W_i\) can guide another round.

\section{PanoWorld-Inverse: Room-Centric Structured Reconstruction}
\label{sec:inverse}

PanoWorld-Inverse maps sparse posed panoramas \(\mathcal P\) to a Gaussian scene \(\mathcal G\) and explicit structure \(\mathcal S\) in one forward pass (Fig.~\ref{fig:inverse}). A shared panoramic backbone supports Gaussian prediction and feature lifting into a voxel pyramid. A room-centric decoder retrieves voxel features and exchanges messages using predicted room--box relations.

\begin{figure}[t]
  \centering
  \includegraphics[width=\linewidth]{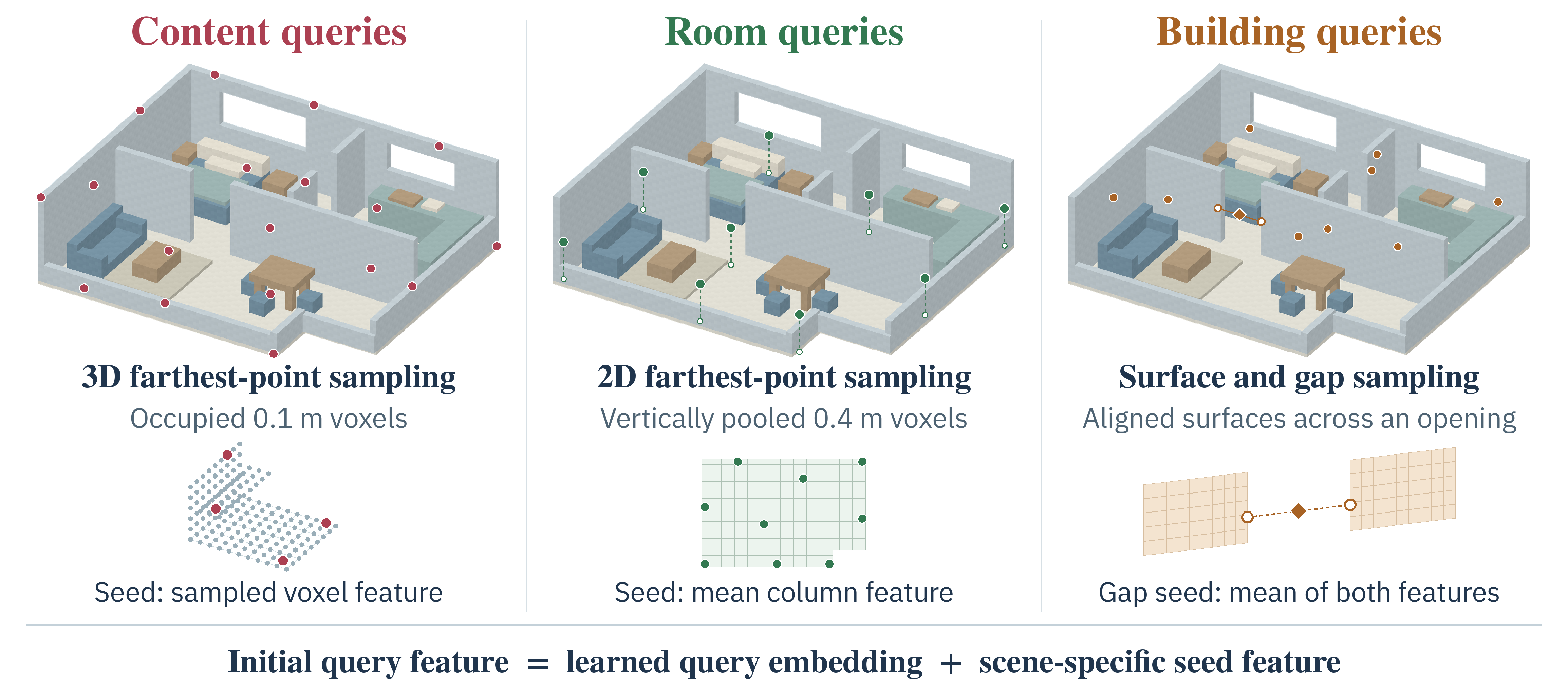}
  \caption{\textbf{Entity-specific query initialization.} We sample content anchors in 3D and room anchors on a vertically pooled grid. Building anchors include surface samples and gap midpoints. The seed feature comes from a single voxel, a pooled column, or a pair of supporting voxels. Each initial query feature is the sum of its seed feature and a learned embedding.}
  \label{fig:query_init}
\end{figure}

\subsection{Shared Scene Representation}

\paragraph{From panoramas to 3D tokens.}
The panoramic backbone provides shared features for Gaussian reconstruction and structured prediction, while the predicted Gaussian centers anchor the structural features in 3D (Fig.~\ref{fig:inverse} (a)). The original PanoWorld-LRM~\citep{jia2026panoworld} uses input room assignments to guide room-aware group attention and mitigate feature ambiguity under cross-room occlusion. We adapt the backbone to take only posed panoramas by removing this attention mechanism and its dependence on room assignments. In PanoWorld-Inverse, we address cross-room ambiguity through more extensive pretraining and a room-centric decoder with explicit structural supervision.

For each patch \(p\), we concatenate its LRM feature and the aligned feature from a frozen DINOv3 encoder~\citep{simeoni2025dinov3}, then project the result to obtain \(\mathbf f_p\). We assign the token \((\mathbf f_p,\mathbf x_p)\) a 3D position \(\mathbf x_p\) given by the approximate geometric median of the patch's predicted Gaussian centers.

\paragraph{Multiscale voxel pyramid.}
We pool patch tokens from all input panoramas in a common 3D frame. For each voxel size \(s\in\{0.1,0.4,1.6\}\,\mathrm{m}\), we independently group the original tokens by position. Each occupied voxel \(C\) stores the mean feature and mean position of its assigned tokens,
\[
(\mathbf f_C,\mathbf x_C)
= \frac{1}{|C|}\sum_{p\in C}(\mathbf f_p,\mathbf x_p).
\]
The structural decoder uses this pyramid to retrieve evidence at query-specific locations and scales. 

\subsection{Entity-Specific Query Initialization and Prediction}

The decoder maintains 256 content queries, 16 room queries, and 96 building queries (Fig.~\ref{fig:inverse}(b)). Each query has a fixed 3D anchor and an initial feature given by the sum of a learned embedding and a scene-specific seed feature (Fig.~\ref{fig:query_init}). The anchor and seed depend on the entity type.

\paragraph{Content queries.}
We use 3D farthest-point sampling (FPS) on occupied \(0.1\,\mathrm{m}\) voxels. Each selected voxel supplies an anchor and its seed feature. The query predicts an object category and an oriented 3D box with an anchor-relative center.

\paragraph{Room queries.}
We average \(0.4\,\mathrm{m}\) voxel features within each vertical column and apply FPS in the horizontal plane. Each selected column supplies a seed feature and an anchor at a common, scene-dependent height. Confidence-weighted orientation votes from room queries define a shared horizontal frame. Each query predicts a room type, floor and ceiling elevations, and a sequence of boundary lines aligned with this frame. Intersecting consecutive active lines, including the last and first, yields a closed footprint.

\paragraph{Building queries.}
We sample candidate vertical surfaces and gaps between aligned patches, adding spatially distributed anchors for coverage. For a gap, we place the anchor midway between its two supporting voxels and average their features. This allows a query to represent an opening even when its center is unoccupied. Each query predicts a building element class, an anchor-relative center, and box dimensions in the shared room frame.

\subsection{Voxel Cross-Attention}

In all six decoder layers, the three query groups select keys and values from the same voxel pyramid using different spatial reference points (Fig.~\ref{fig:inverse}(c)).

\paragraph{Content queries.}
Content queries attend to the neighborhoods around their fixed anchors at all three scales throughout decoding.

\paragraph{Room queries.}
Each room query attends to coarse voxels (\(1.6\,\mathrm{m}\)) across the home in every layer for global context. For local evidence, the first layer uses multiscale neighborhoods around the fixed anchor. From the second layer onward, each vertex of the preceding layer's predicted footprint defines a 3D reference point halfway between the predicted floor and ceiling. The query attends to nearby fine-scale voxels (\(0.1\,\mathrm{m}\)) around each reference point and averages the resulting updates using the predicted vertex-validity probabilities as weights.

\paragraph{Building queries.}
Each building query attends to multiscale neighborhoods around its fixed
3D anchor in every layer. From the second layer onward, it also attends to
multiscale neighborhoods around the vertices of the 3D box predicted by the
preceding layer. We average the per-vertex updates and combine the result
with the anchor-based update by a weighted sum.

\subsection{Room-Centric Relation Attention}

A room boundary helps localize furniture and openings, while these entities can provide evidence for a partially observed boundary. After voxel cross-attention in layers 4--6, room queries therefore exchange messages bidirectionally with both content and building queries (Fig.~\ref{fig:inverse}(d)). All four directions use the current query features and the geometry predicted by the preceding layer.

\paragraph{Geometry-biased attention.}
For each room--box pair, a descriptor \(\mathbf g_{ij}\) encodes the box center and extent relative to the room, soft containment of the box center, its distance to the nearest room boundary segment, vertical overlap, both class confidences, and room polygon validity. For building elements, we additionally encode the angle between the dominant horizontal box axis and the nearest boundary segment using a doubled-angle representation and a validity flag. For each interaction direction, an MLP maps the descriptor to a bounded bias for each attention head \(h\):
\[
a_{ij}^{h}
= \frac{(\mathbf q_i^{h})^\top \mathbf k_j^{h}}{\sqrt{d_h}}
  + 2\tanh\!\bigl([\phi(\mathbf g_{ij})]_h\bigr).
\]
This soft weighting allows a doorway on a shared boundary to exchange evidence with both adjacent rooms.

\paragraph{Message aggregation.}
Each head includes a null slot with zero logit and zero value. When the source queries receive low logits, the null slot absorbs more attention weight, attenuating their contribution. A learned scalar sigmoid gate for each layer and direction scales the projected multi-head message before residual addition. We compute all four messages before updating any query. Each room query receives the sum of its content and building messages, and each box query receives a message from the room group.

\subsection{Joint Reconstruction and Learning Objectives}

A single forward pass through the panoramic LRM provides the Gaussian scene and the features for structured prediction. We train both on the same scene with
\[
\mathcal L
= \lambda_{\mathrm{GS}}\mathcal L_{\mathrm{GS}}
+ \frac{\lambda_{\mathrm S}}{3}
  \bigl(\mathcal L_{\mathrm R}+\mathcal L_{\mathrm B}+\mathcal L_{\mathrm O}\bigr),
\]
where \(\lambda_{\mathrm{GS}}=0.5\) and \(\lambda_{\mathrm S}=0.25\).

\paragraph{Gaussian reconstruction.}
We supervise rendered target views with an RGB mean squared error and a VGG-based perceptual loss. At valid input pixels, we supervise the predicted radial distance in log space. We also regularize the mean Gaussian opacity.

\paragraph{Room supervision.}
We match ordinary queries to ground truth independently for each entity type at each decoder layer using Hungarian matching~\citep{carion2020endtoendobjectdetectiontransformers}, and use focal loss~\citep{lin2017focal} for classification. For a matched room with \(K\) ground-truth vertices, we decode the predicted footprint at length \(K\). Let \(\hat{\mathbf p}_k\) and \(\mathbf p_k\) denote predicted and ground-truth vertices, respectively. To account for the choice of starting vertex and winding direction, we use
\[
\mathcal L_{\mathrm{vert}}
= \min_{\substack{s\in\{0,\ldots,K-1\}\\ \epsilon\in\{-1,1\}}}
  \frac{1}{2K}\sum_{k=0}^{K-1}
  \left\|\hat{\mathbf p}_k
  -\mathbf p_{(s+\epsilon k)\bmod K}\right\|_1 .
\]
Prefix and endpoint losses supervise the active vertex count. A rasterized Dice loss and a symmetric boundary distance supervise the footprint interior and boundary. We also supervise floor and ceiling elevations and the shared horizontal frame. At the final layer, we penalize overlap between matched room footprints decoded at their predicted lengths.

\paragraph{Building and content supervision.}
Both box branches use an \(L_1\) center loss normalized by scene extent. For building elements, let \(E=R\,\mathrm{diag}(\mathbf s)\) collect the oriented box edges, where \(R\) and \(\mathbf s\) denote the ground-truth rotation and dimensions. We supervise the predicted edges \(\hat E\) up to equivalent box frames:
\[
\mathcal L_{\mathrm{edge}}
= \min_{P\in\mathcal P_{+}}
  \operatorname{SmoothL1}\!\left(
    \frac{\hat E-EP}{\max(\|\mathbf s\|_2,\,0.1\,\mathrm m)}
  \right),
\]
where \(\mathcal P_{+}\) contains the orientation-preserving signed permutation matrices. For scene contents, we supervise log dimensions and a 6D rotation representation~\citep{zhou2019rotation}. Categories with a defined facing direction use the annotated frame. For the remaining categories, we minimize the joint size and rotation loss over four quarter-turns about the local vertical axis, permuting the dimensions with the axes.

\paragraph{Decoder supervision.}
We average the per-layer set losses and add the final-layer room overlap penalty once. Following DINO~\citep{zhang2022dino}, each branch also uses training-only denoising queries with perturbed annotations and known assignments. Self-attention masks prevent ordinary queries from attending to denoising queries, and only ordinary queries enter room-centric relation attention.

\begin{table}[t]
  \centering
  \caption{Geometric conditions supplied to PanoWorld.
  \emph{Keep} retains the reconstructed geometry, \emph{Edit} supplies
  a revised configuration, and \emph{Omit} leaves the corresponding
  contents for the generator to synthesize.}
  \label{tab:edit-levels}

  \small
  \setlength{\tabcolsep}{2.5pt}
  \begin{tabularx}{\columnwidth}
    {@{}>{\raggedright\arraybackslash}X ccc@{}}
    \toprule
    \multirow[c]{2}{*}{\textbf{Editing level}}  & Fine        & Major furniture & Architectural \\
    \multirow[c]{2}{*}{}   & furnishings & and fixtures    & layout        \\
    \midrule
    L0: Restyling                 & Keep & Keep & Keep \\
    L1: Furnishing removal        & Omit & Keep & Keep \\
    L2: Furniture reconfiguration & Omit & Edit & Keep \\
    L3: Layout reconfiguration    & Omit & Edit & Edit \\
    \bottomrule
  \end{tabularx}
\end{table}

\section{Closing the Loop: Whole-House Asset Generation}
\label{sec:closing-the-loop}

Starting from the white model \(\mathcal W_0\) reconstructed from one observed home, PanoWorld~2.0 generates multiple whole-house panorama sequences and reconstructs each sequence into a distinct 3D asset (Fig.~\ref{fig:teaser}). Each branch can vary the style reference, the geometry supplied to the generator, or both.

\subsection{Geometric Conditions for Generation}

PanoWorld-Edit controls which parts of the reconstructed geometry guide each branch. Its four editing levels distinguish fine furnishings (small furniture and accessories), major furniture and fixtures, and the architectural layout (room regions and building elements). Table~\ref{tab:edit-levels} summarizes how each level constructs the white model \(\widetilde{\mathcal W}_i\) used for generation. Appearance is synthesized at every level.

At L0, different style references can be applied to the same white model. L1 removes fine furnishings from the guide, allowing their categories and placement to vary during synthesis. L2 additionally specifies a new configuration of major furniture through its categories, positions, and orientations. L3 also revises the architectural layout and places major furniture within it. For a revised layout, target camera poses must lie in valid locations in the edited home.

\begin{figure}[t]
  \centering
  \includegraphics[width=\linewidth]{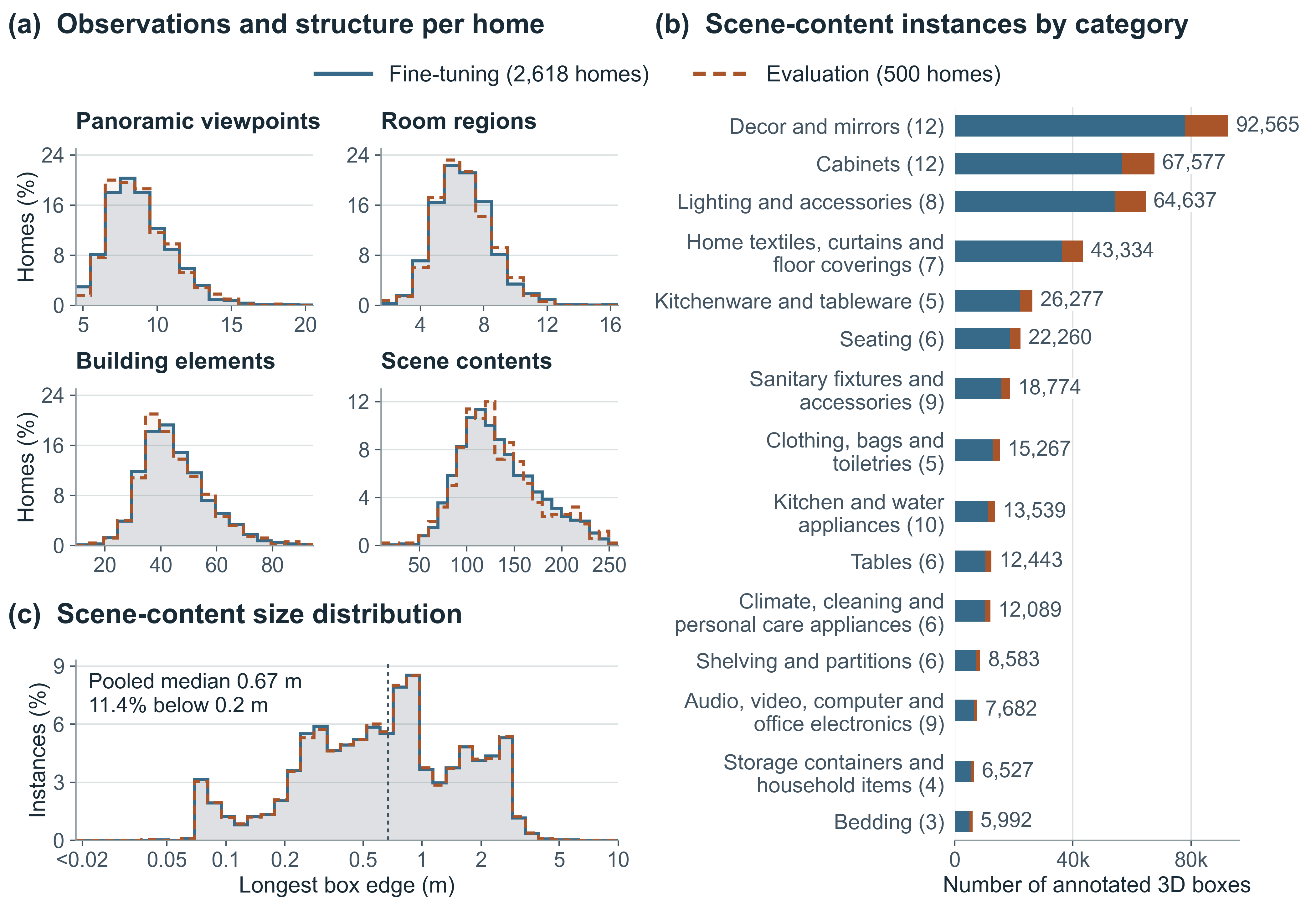}
  \caption{\textbf{Statistics of the 3,118-home benchmark.} (a) Distributions of panoramic viewpoints, room regions, building elements, and scene contents per home, normalized separately for the fine-tuning and evaluation splits. (b) Number of annotated 3D boxes in each of the 15 broad scene-content categories, broken down by split. Parentheses indicate the number of fine-grained classes in each category. Together, the 15 categories comprise 108 fine-grained classes. (c) Object size distribution measured by the longest edge of each oriented 3D bounding box.}
  \label{fig:benchmark_overview}
\end{figure}

\subsection{Panorama Generation and Asset Reconstruction}

For branch \(i\), we render panoramic geometric guides from \(\widetilde{\mathcal W}_i\) at the target poses \(\mathbf T_i\). Conditioned on these guides and a style reference \(s_i\), PanoWorld~\citep{jia2026panoworld} synthesizes a whole-house panorama sequence, using its dynamic Gaussian spatial memory to carry appearance information across views.

Pairing each generated panorama with its target pose gives a new observation set \(\mathcal P_i\). PanoWorld-Inverse reconstructs a Gaussian scene \(\mathcal G_i\) and explicit structure \(\mathcal S_i\) from these observations. This second reconstruction allows furnishings introduced during synthesis to enter the asset when they are visible in the generated views. We assemble a new white model \(\mathcal W_i\) from the recovered structure using the same procedural assembly and asset library as for the observed home. Each branch thus yields a complete asset \(\mathcal A_i=(\mathcal P_i,\mathcal G_i,\mathcal S_i,\mathcal W_i)\), whose white model can guide a subsequent generation round.

\begin{table*}[t]
  \centering
  \caption{Whole-house reconstruction on 500 held-out homes. Rendering metrics compare Gaussian renderings with the input images at their original camera poses. Structural metrics evaluate room footprints and oriented 3D boxes. PanoWorld-Inverse predicts the Gaussian scene and all three types of structure in a single forward pass. A dash denotes a task outside the reported comparison.}
  \label{tab:whole-house-reconstruction}

  \small
  \setlength{\tabcolsep}{2.5pt}
  \begin{tabular*}{\textwidth}{@{\extracolsep{\fill}}l c ccc cc cc cc@{}}
    \toprule
    \multirow[c]{3}{*}{\textbf{Method}}
      & \multirow[c]{3}{*}{\textbf{Params (B)}}
      & \multicolumn{3}{c}{\textbf{Gaussian reconstruction}}
      & \multicolumn{6}{c}{\textbf{Structured scene understanding}} \\
    \cmidrule{3-11}
      & & \multicolumn{3}{c}{Input-view rendering}
        & \multicolumn{2}{c}{Room regions}
        & \multicolumn{2}{c}{Building elements}
        & \multicolumn{2}{c}{Scene contents} \\
    \cmidrule{3-11}
      & & PSNR$\uparrow$ & SSIM$\uparrow$ & LPIPS$\downarrow$
        & F1@.25 & F1@.50
        & F1@.25 & F1@.50
        & F1@.25 & F1@.50 \\
    \midrule
    DA3-Giant~\citep{depthanything3}
      & 1.36 & 18.65 & 0.7610 & 0.4434 & -- & -- & -- & -- & -- & -- \\
    Splatter-360~\citep{Chen_2025_CVPR} 
      & 0.04 & 20.78 & 0.7837 & 0.3907 & -- & -- & -- & -- & -- & -- \\
    MVP~\citep{kang2025multi}
      & 0.24 & 21.96 & 0.8416 & 0.3252 & -- & -- & -- & -- & -- & -- \\
    AdaptSplat~\citep{xing2026adaptsplatadaptingvisionfoundation}
      & 0.36 & 23.48 & 0.8650 & 0.2807 & -- & -- & -- & -- & -- & -- \\
    PanoWorld-LRM~\citep{jia2026panoworld} (w/ Room IDs)
      & 0.24 & 29.11 & 0.8903 & 0.2348 & -- & -- & -- & -- & -- & -- \\
    \midrule
    NadirFloorNet~\citep{pintore2025nadirfloornet} (SFT) 
      & 0.08 & -- & -- & -- & 71.61\% & 64.18\% & -- & -- & -- & -- \\
    DA3-Giant + RoomFormer~\citep{yue2023roomformer} (SFT) 
      & 1.36 + 0.04 & -- & -- & -- & 77.04\% & 73.31\% & 44.21\% & 18.55\% & -- & -- \\
    DA3-Giant + PolyRoom~\citep{liu2024polyroom} (SFT) 
      & 1.36 + 0.26 & -- & -- & -- & 67.02\% & 62.41\% & 18.79\% & 5.15\% & -- & -- \\
    DA3-Giant + V-DETR~\citep{shen2024v} (SFT) 
      & 1.36 + 0.08 & -- & -- & -- & -- & -- & -- & -- &30.44\% & 20.58\% \\
    DA3-Giant + SpatialLM~\citep{mao2025spatiallm} (SFT)
      & 1.36 + 0.60 & -- & -- & -- & -- & -- & 58.21\% & 34.71\% & 27.71\% & 16.07\% \\
    \midrule
    \textbf{PanoWorld-Inverse (Ours)}
      & 0.65 & 29.42 & 0.8910 & 0.2256 & 84.46\% & 80.61\% & 64.82\% & 34.10\% & 39.80\% & 22.50\% \\
      \textbf{PanoWorld-Inverse (Ours + SFT)}
      & 0.65 & \textbf{30.37} & \textbf{0.8980} & \textbf{0.2159} & \textbf{89.71\%} & \textbf{87.47\%} & \textbf{75.28\%} & \textbf{53.69\%} & \textbf{41.28\%} & \textbf{23.56\%} \\
    \bottomrule
  \end{tabular*}
\end{table*}

\begin{figure*}[t]
  \centering
  \includegraphics[width=\textwidth]
  {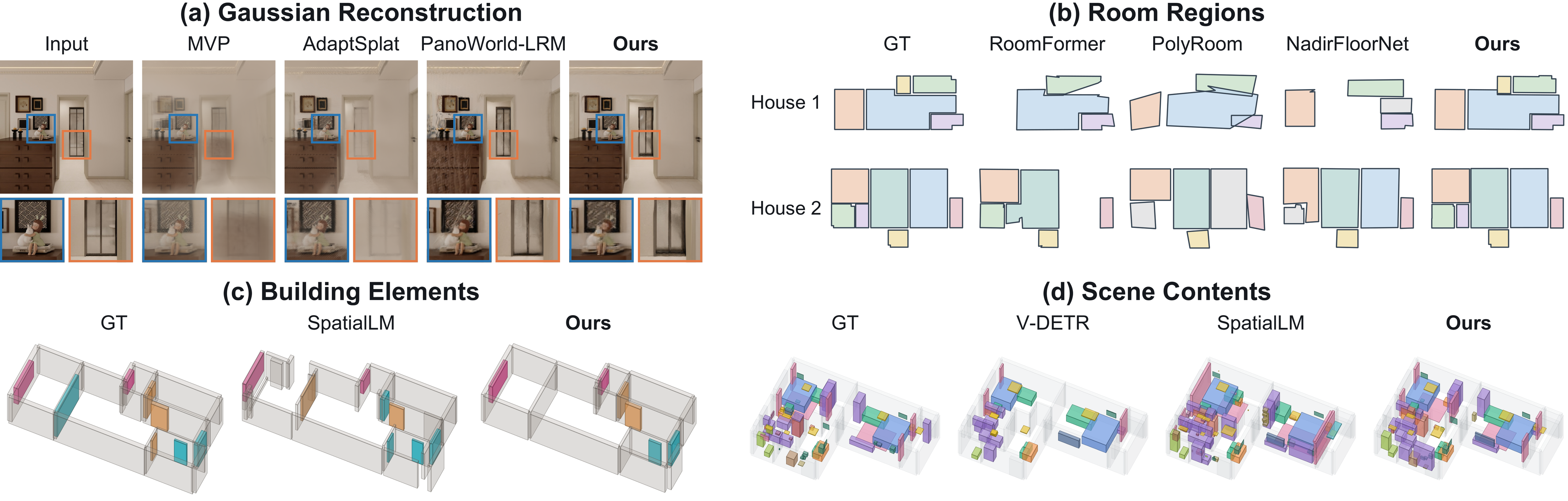}
  \caption{\textbf{Qualitative comparisons of whole-house reconstruction.}
  (a) Gaussian renderings at an input camera pose, with enlarged crops
  of the two marked regions.
  (b) Ground-truth and predicted room polygons for two homes.
  (c,d) Oriented 3D boxes for building elements and scene contents,
  respectively, colored by semantic category.
  PanoWorld-Inverse (Ours) predicts the Gaussian scene and all three
  types of structure in a single forward pass.}
  \label{fig:qualitative-comparison}
\end{figure*}

\section{Experiments}

\label{sec:experiments}
\subsection{Dataset and Evaluation Protocol}

We introduce a public benchmark of 3,118 whole-house scenes from commercial residential design projects. Professional interior designers selected and arranged the furnishings in each home, so the scenes capture how furniture and other objects are placed within rooms in practice. Each scene pairs posed panoramas with spatially aligned annotations of room regions, building elements, and scene contents. Room regions are annotated as polygons with floor and ceiling elevations and one of nine room types. The annotations distinguish five classes of building elements and 108 fine-grained classes of furniture and other objects across 15 broader categories.

We split the benchmark by home, allocating 2,618 scenes to supervised fine-tuning and reserving 500 for evaluation. The fine-tuning split allows pretrained models to adapt to a common task definition, label taxonomy, and output format. We compare methods on their supported outputs using the same held-out homes and input panoramas. PanoWorld-Inverse follows this protocol after pretraining on a separate private dataset of 500,000 simulated residential scenes with procedurally generated layouts.

Figure~\ref{fig:benchmark_overview} summarizes the number of panoramic viewpoints and annotated entities per home across the two splits, together with the prevalence of the 15 broad scene-content categories. Scene contents exhibit substantial scale variation, with 11.43\% of instances measuring less than \(0.2\,\mathrm{m}\) and 12.67\% exceeding \(2.0\,\mathrm{m}\) along their longest dimension, motivating multiscale feature aggregation for structured reconstruction.

\begin{figure*}[tp]
  \centering
  \includegraphics[
    width=\linewidth,
    height=0.76\textheight,
    keepaspectratio
  ]{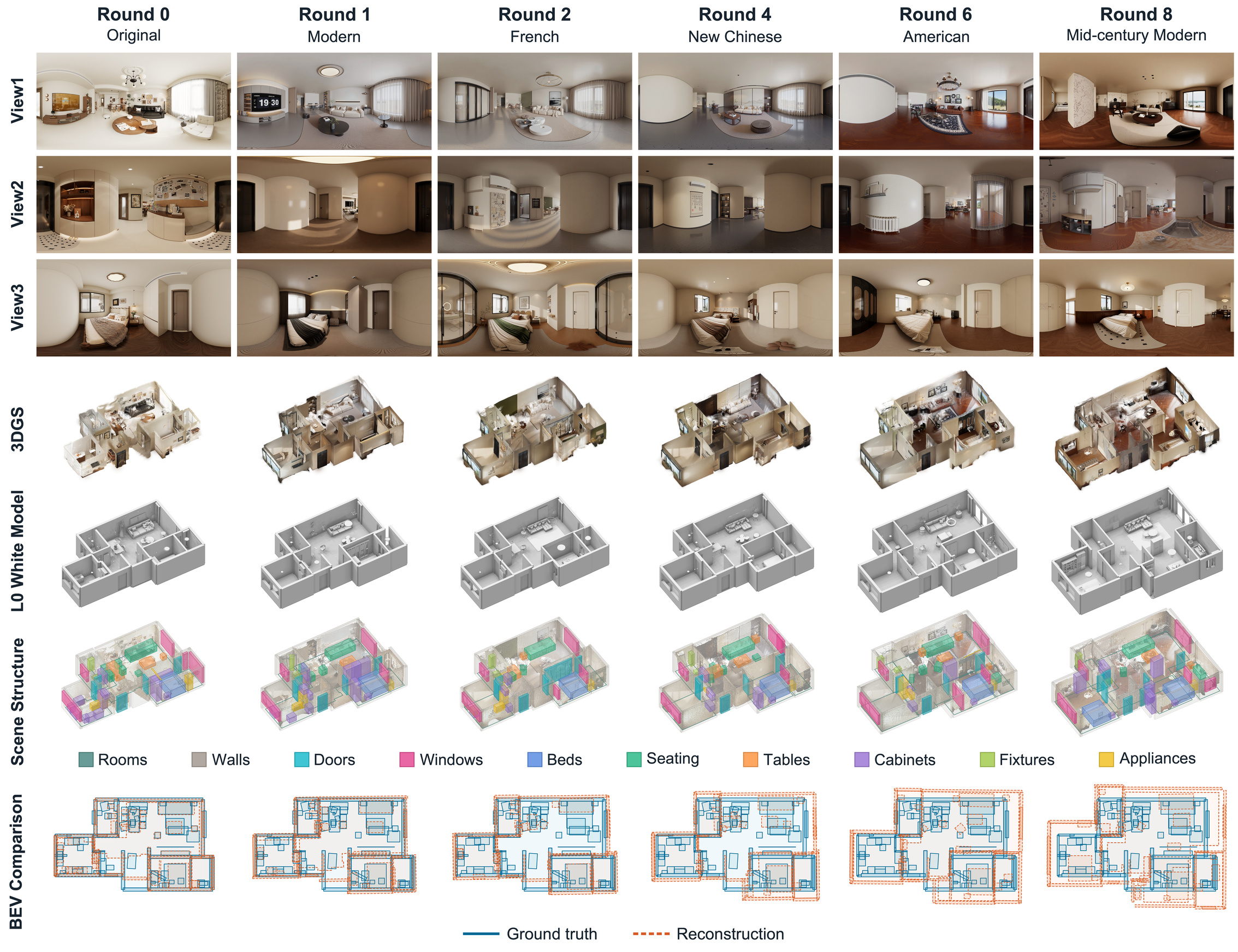}
  \caption{\textbf{Structural fidelity across successive generation--reconstruction rounds.}
Round~0 shows the original observations and initial reconstruction, followed by selected rounds with distinct style references. From top to bottom, we show panoramas at three fixed viewpoints, the reconstructed 3DGS, the complete white model (L0), color-coded 3D scene structure, and top-down
comparisons between the reconstructed structure (dashed orange) and the original ground truth (solid blue). At each round, the reconstructed white model is filtered at L1 to condition the subsequent generation.}
  \label{fig:loop-rounds}
\end{figure*}

\subsection{Whole-House Reconstruction}
\label{sec:whole-house-reconstruction}

Table~\ref{tab:whole-house-reconstruction} compares Gaussian reconstruction and structured scene understanding on 500 held-out homes. We report PanoWorld-Inverse both before and after supervised fine-tuning (SFT) on the 2,618 training scenes. With 0.65B parameters, PanoWorld-Inverse jointly predicts a renderable Gaussian scene and all three types of spatial structure in a single forward pass, achieving the best results across all nine metrics after fine-tuning.

\paragraph{Input-view rendering fidelity.}
We compare against DA3-Giant~\citep{depthanything3}, Splatter-360~\citep{Chen_2025_CVPR}, MVP~\citep{kang2025multi}, AdaptSplat~\citep{xing2026adaptsplatadaptingvisionfoundation}, and PanoWorld-LRM~\citep{jia2026panoworld}. We render each reconstructed Gaussian scene at the input camera poses and compute PSNR, SSIM~\citep{wang2004ssim}, and LPIPS~\citep{zhang2018lpips} against the corresponding input images at a common projection and resolution. Notably, even before fine-tuning, PanoWorld-Inverse surpasses PanoWorld-LRM across all three metrics despite requiring no input room assignments.

\paragraph{Structured scene understanding.}
We compare PanoWorld-Inverse with RoomFormer~\citep{yue2023roomformer} and PolyRoom~\citep{liu2024polyroom} on both room regions and building elements, and additionally with NadirFloorNet~\citep{pintore2025nadirfloornet} on room regions. SpatialLM~\citep{mao2025spatiallm} is evaluated on building elements and scene contents, and V-DETR~\citep{shen2024v} on scene contents. All point-cloud-based pipelines use point clouds reconstructed by DA3-Giant from the same input panoramas.
We report instance-level F1 scores under one-to-one matching at IoU thresholds of 0.25 and 0.50. Rooms are matched by 2D footprint IoU regardless of room type. For building elements and scene contents, we use class-aware matching based on oriented 3D box IoU, with a common category mapping for each entity group.

\begin{table}[t]
  \centering
  \caption{Structural fidelity at L1 on 10 held-out homes.
  We report F1@0.50 (\%) against the original annotations.
  Round~0 is the initial reconstruction.}
  \label{tab:loop-consistency}
  \small
  \setlength{\tabcolsep}{2pt}
  \begin{tabularx}{\linewidth}{@{}l*{6}{>{\centering\arraybackslash}X}@{}}
    \toprule
    \multirow[c]{2}{*}{\textbf{Entity}}
      & \multicolumn{6}{c}{\textbf{Round}} \\
    \cmidrule{2-7}
      & 0 & 1 & 2 & 4 & 6 & 8 \\
    \midrule
    Room regions     & 93.69\% & 94.34\% & 85.71\% & 68.69\% & 57.45\% & 41.30\% \\
    Building elements & 58.09\% & 32.76\% & 18.02\% & 6.73\% & 4.46\%& 3.63\% \\
    Major furniture and fixtures & 40.00\% & 21.81\% & 11.66\% & 5.26\% & 0.64\% & 0.33\% \\
    \bottomrule
  \end{tabularx}
\end{table}

As shown in Table~\ref{tab:whole-house-reconstruction}, fine-tuned PanoWorld-Inverse achieves the highest F1 scores across all three entity groups at both IoU thresholds. At 0.50 IoU, it achieves 87.47\%, 53.69\%, and 23.56\% F1 for room regions, building elements, and scene contents, respectively, outperforming the strongest corresponding baselines by 14.16, 18.98, and 2.98 percentage points. The gains are particularly pronounced for room regions and building elements. Scene contents remain challenging across methods, partly due to the prevalence of small objects (Fig.~\ref{fig:benchmark_overview}(c)), for which even minor localization errors can substantially reduce 3D IoU.

\begin{figure*}[tp]
  \centering
  \IfFileExists{figures/loop_diversity_under3MB.png}{%
    \includegraphics[
      width=\linewidth,
      height=0.76\textheight,
      keepaspectratio
    ]{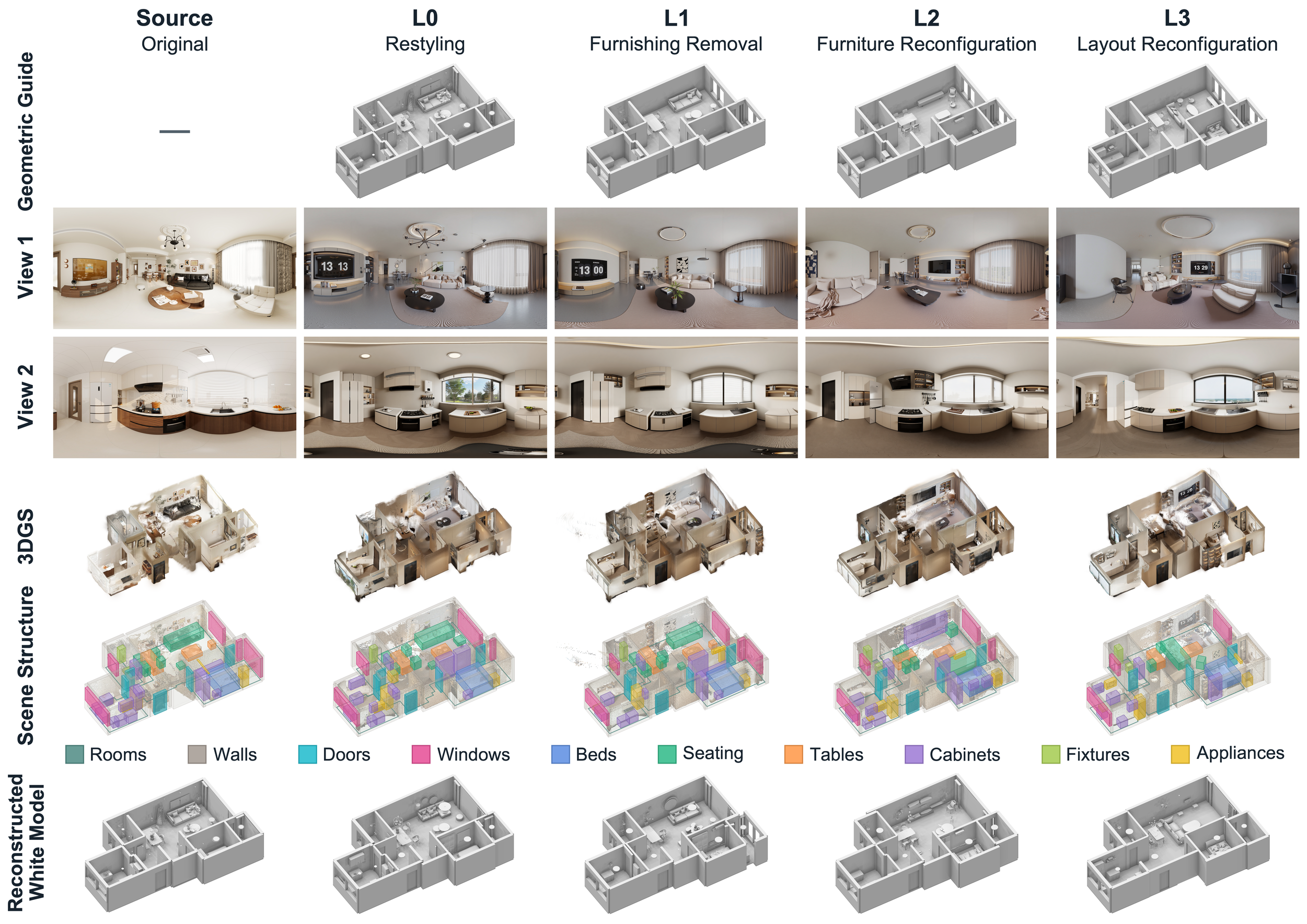}%
  }{%
    \fbox{
      \begin{minipage}[c][0.23\linewidth][c]
      {\dimexpr\linewidth-2\fboxsep-2\fboxrule\relax}
        \centering
        \small
        \begin{tabularx}{0.96\linewidth}
        {@{}l*{5}{>{\centering\arraybackslash}X}@{}}
          \toprule
          & Source & L0 & L1 & L2 & L3 \\
          \midrule
          Geometric guide           & & & & & \\[5pt]
          Panorama                  & & & & & \\[5pt]
          3DGS                      & & & & & \\[5pt]
          Reconstructed white model & & & & & \\
          \bottomrule
        \end{tabularx}
      \end{minipage}
    }
  }
  \caption{\textbf{Asset diversity from a single home.} The source column shows the original panoramas and their reconstruction. Four independent branches use the same style reference and different geometric guides (L0--L3). From top to bottom, the rows show the input guide, panoramas at two viewpoints, the reconstructed Gaussian scene, color-coded 3D structure, and the reconstructed white model. The source has no input guide.}
  \label{fig:loop-diversity}
\end{figure*}

\paragraph{Effect of supervised fine-tuning.}
Even before fine-tuning on the benchmark, PanoWorld-Inverse outperforms the strongest fine-tuned baseline on five of the six structural metrics, with the sole exception of building element F1 at 0.50 IoU (34.10\% vs.\ 34.71\%). Supervised fine-tuning further improves all nine reconstruction metrics, with the largest
structural gain observed for building elements at 0.50 IoU, where F1 increases from 34.10\% to 53.69\% (+19.59 percentage points).

\paragraph{Qualitative comparisons.}
In Fig.~\ref{fig:qualitative-comparison}(a), PanoWorld-Inverse
resolves the thin vertical frame in the orange crop more clearly
than MVP and AdaptSplat, with fewer streaks on the cabinet front
than PanoWorld-LRM.
In (b), our model recovers the small room along the upper edge
of House~1 and separates the two adjacent rooms in the lower-left
corner of House~2.
In (c), the reconstructed walls follow the ground-truth layout,
although our model misses a doorway in the left partition.
In (d), our model recovers more of the clustered furnishings
on the left than V-DETR, while some smaller objects remain
undetected.

\subsection{Closed-Loop Whole-House Asset Generation}
\label{sec:closed-loop-generation}

We use the fine-tuned PanoWorld-Inverse from
Table~\ref{tab:whole-house-reconstruction} to examine how well successive
rounds preserve the source geometry and how different geometric conditions
shape the assets generated from a single home.

\paragraph{Structural fidelity across rounds.}
We select 10 held-out homes by stratified random sampling based on room
and viewpoint counts. For each home, we reconstruct the input panoramas
(round~0) and run eight generation--reconstruction rounds at fixed camera
poses. All homes follow the same sequence of eight distinct styles.
At each round, we apply L1 to the preceding reconstruction, retaining
the architectural layout, major furniture, and fixtures in the white
model while removing fine furnishings. PanoWorld synthesizes panoramas
under these constraints, and PanoWorld-Inverse reconstructs the asset
for the next round.

We evaluate rounds 0, 1, 2, 4, 6, and 8 against the original annotations using the matching protocol in Section~\ref{sec:whole-house-reconstruction}. We include all room regions and building elements and apply the same L1 category filter to predicted and ground-truth scene contents.

As shown in Table~\ref{tab:loop-consistency}, room regions exhibit relatively high structural fidelity in the early rounds, with F1 scores of 93.69\%, 94.34\%, and 85.71\% at rounds 0, 1, and 2, respectively. Building elements and major furniture exhibit a faster decline in geometric agreement with the source. By round~8, the F1 scores decrease to 41.30\%, 3.63\%, and 0.33\% for the three entity groups, respectively.

Figure~\ref{fig:loop-rounds} illustrates the accumulation of geometric deviations across successive rounds. Despite substantial changes in appearance, the generated homes remain visually plausible and retain recognizable spatial configurations in the early rounds. The reconstructed 3D structures and top-down comparisons reveal increasingly pronounced discrepancies in object placement, architectural geometry, and eventually room boundaries. Each round involves panorama generation, Gaussian reconstruction, structured prediction, and white-model assembly. Geometric deviations introduced at any stage can propagate through the reconstructed white model and accumulate over subsequent rounds.
The reported scores therefore characterize the cumulative geometric drift of the entire closed-loop framework relative to the source scene.

\paragraph{Diversity from a single home.}
We generate four branches independently from the same initial reconstruction, holding the style reference fixed across editing levels (Table~\ref{tab:edit-levels}). L0 retains the full white model,
L1 removes fine furnishings, L2 additionally reconfigures major furniture, and L3 also changes the architectural layout. Figure~\ref{fig:loop-diversity} pairs each input guide with the generated panoramas and the resulting 3D asset. Comparing the input and recovered white models shows how closely each asset follows its guide and where newly synthesized furnishings appear.

\subsection{Ablation Studies}
\label{sec:ablation}

\begin{table}[t]
  \centering
  \caption{Ablation studies of PanoWorld-Inverse. All variants
  are trained on the same subset of 50,000 pretraining scenes
  and evaluated on 500 held-out homes from the same distribution.
  We report input-view PSNR (dB) and F1 (\%) at 0.50 IoU.
  Bold indicates the best result in each column.}
  \label{tab:ablation}
  \small
  \setlength{\tabcolsep}{2pt}
  \begin{tabular*}{\linewidth}
    {@{\extracolsep{\fill}}lcccc@{}}
    \toprule
    \multirow[c]{2}{*}{\textbf{Variant}}
      & \multirow[c]{2}{*}{\textbf{PSNR}}
      & \multicolumn{3}{c}{\textbf{F1@0.50 (\%)}} \\
    \cmidrule{3-5}
      & & Rooms & Elements & Contents \\
    \midrule
    Detached LRM outputs
      & 26.33 & 89.04 & 69.69 & 38.25 \\
    Fixed local anchors only
      & 28.51 & 84.70 & 67.33 & 39.12 \\
    No relation attention
      & 28.44 & 88.99 & 67.13 & 37.55 \\
    No geometric bias
      & 28.10 & 91.36 & 71.05 & \textbf{39.61} \\
    \midrule
    \textbf{Full model}
      & \textbf{28.68} & \textbf{94.57}
      & \textbf{72.27} & 39.56 \\
    \bottomrule
  \end{tabular*}
\end{table}

To isolate the contributions of the key components of
PanoWorld-Inverse, we independently train each variant in
Table~\ref{tab:ablation}, including the full model, on a fixed
subset of 50,000 scenes from our private pretraining dataset.
All variants share the same backbone initialization,
optimization settings, and training budget. We evaluate them
without further fine-tuning on 500 held-out scenes from the
same distribution, following the evaluation protocol in
Section~\ref{sec:whole-house-reconstruction}.

\paragraph{Shared scene representation.}
We detach the LRM features and predicted Gaussian centers before feature lifting (Fig.~\ref{fig:inverse}(a)), preventing structural supervision from updating the reconstruction backbone while preserving the forward computation. This reduces PSNR by \(2.35\,\mathrm{dB}\) and lowers F1 across all three entity types, with the largest drop of 5.53 percentage points for room regions. These results suggest that structural supervision also benefits Gaussian reconstruction by shaping the shared scene representation.

\paragraph{Geometry-guided voxel sampling.}
We restrict local voxel sampling to fixed anchors throughout decoding, retaining multiscale sampling and global room context while removing sampling around predicted room contours and box vertices (Fig.~\ref{fig:inverse}(c)). Room and building element F1 decrease by 9.87 and 4.94 percentage points, respectively, while scene content F1 changes by only 0.44 points. This suggests that adapting the sampling locations to the predicted spatial extent is particularly beneficial for recovering room boundaries and building elements.

\paragraph{Room-centric relation attention.}
Removing relation attention from decoder layers~4--6 (Fig.~\ref{fig:inverse}(d)) reduces F1 by 5.58, 5.14, and 2.01 percentage points for room regions, building elements, and scene contents, respectively, highlighting the benefit of bidirectional information exchange between rooms and both box groups. To further isolate the contribution of geometric reasoning, we retain these interactions but remove the geometric bias from the attention logits. Introducing the bias improves room and building element F1 by 3.21 and 1.22 percentage points, respectively, while leaving scene content F1 nearly unchanged. These results indicate that feature exchange benefits all three entity types, with explicit geometric cues providing additional gains for architectural layout reconstruction.

\section{Conclusion and Limitations}

We presented PanoWorld 2.0, a unified framework that closes the loop between whole-house reconstruction and generation, enabling a single observed home to give rise to multiple structured and renderable 3D assets. At its core, PanoWorld-Inverse jointly recovers a Gaussian scene and explicit multilevel spatial structure through a shared scene representation, entity-specific queries, and room-centric relation attention. By integrating structured reconstruction with hierarchical geometric editing and conditional panorama generation, PanoWorld 2.0 supports variation in appearance, scene contents, and architectural layout while recovering reusable 3D assets from the generated observations. This framework opens up opportunities for scalable 3D asset creation from limited real-world observations.

\paragraph{Limitations.}
Accurate reconstruction of small furniture and decorative objects remains challenging. Such objects often occupy few pixels in panoramic images and are frequently occluded, while even minor localization errors can substantially reduce their 3D IoU. These factors may partly explain the comparatively low F1 scores for scene contents in Table~\ref{tab:whole-house-reconstruction}. The shared orthogonal frame also limits the reconstruction of non-Manhattan layouts and rooms with different dominant orientations. Moreover, the assembled white models approximate furniture geometry using retrieved proxies, limiting fine-grained geometric fidelity. Finally, deviations from geometric guidance during generation and reconstruction errors on synthesized panoramas may compound over successive rounds, leaving long-term structural stability an open challenge.

\bibliographystyle{ACM-Reference-Format}
\bibliography{panoworld-references}

\end{document}